\documentclass[letterpaper, 10 pt, conference]{ieeeconf}  % Comment this line out if you need a4paper

\usepackage[T1]{fontenc}
\usepackage{newunicodechar}
\newunicodechar{’}{'}
\usepackage{xcolor}
\IEEEoverridecommandlockouts
\usepackage{amsmath}
\usepackage{amssymb}
\usepackage{bm}
\usepackage{booktabs}
\usepackage{multirow}
\usepackage{graphicx}
\graphicspath{{figures/}}
\graphicspath{{figures/}}
\usepackage{cite}
\usepackage{flafter}

\title{\LARGE \bf
LumiBench: Benchmarking Illumination Robustness in Robotic Manipulation Policies
}

\author{%
    Yiman Pang$^{1}$,
    Haoming Gu$^{1}$,
    Wenjie Zhang$^{1}$,
    Yu Yan$^{1}$,
    Xiangyu Chen$^{1}$,
    Mingqian Zhou$^{2}$,\\
    Zhengtu Liang$^{1}$,
    Boyang Cai$^{1}$,
    Tao Wang$^{1}$,
    Renjing Xu$^{1,\dagger}$%
    \thanks{$^{1}$The Hong Kong University of Science and
    Technology (Guangzhou), Guangzhou, China.}%
    \thanks{$^{2}$University of Cambridge, Cambridge,
    United Kingdom.}%
    \thanks{$^{\dagger}$Corresponding author: Renjing Xu.}%
}

\begin{document}

\maketitle
\thispagestyle{empty}
\pagestyle{empty}

\begin{abstract}

Illumination shifts can substantially degrade the performance of robotic
manipulation policies, yet existing benchmarks typically treat illumination
as a single perturbation factor, leaving its internal structure underexplored.
We introduce LumiBench, an illumination-centric diagnostic benchmark that
organizes lighting variations by their dominant physical mechanisms and
evaluates them through paired nominal--perturbed rollouts. LumiBench further
introduces within-condition severity sweeps to distinguish sensitivity to
perturbation onset from degradation under increasing perturbation strength.
We instantiate LumiBench in RoboTwin 2.0 and evaluate five representative
policy families across ten manipulation tasks. Our results show that
illumination robustness is strongly policy, task, and mechanism-dependent,
while severity sweeps reveal progressive, onset-dominated, and strongly
policy-specific response patterns. Controlled physical experiments further reproduce the strong Spot
vulnerability observed in simulation, providing representative evidence that
selected illumination sensitivities persist under real lighting changes.

\end{abstract}

\begin{figure*}[t]
\centering
\includegraphics[width=\textwidth]{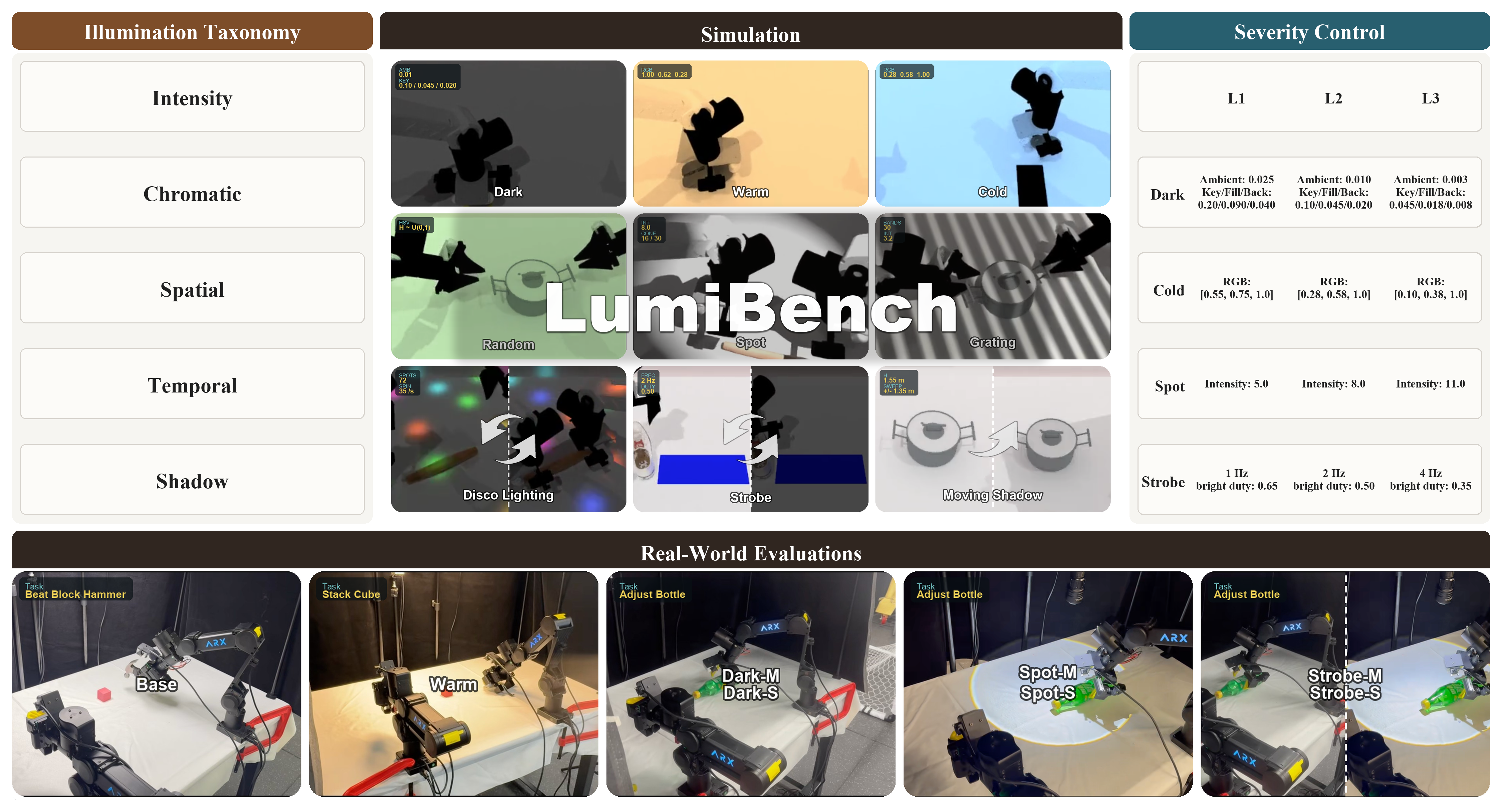}
\caption{\textbf{LumiBench overview.} LumiBench organizes illumination
perturbations into five mechanisms---intensity, chromaticity, spatial
non-uniformity, temporal variation, and dynamic shadows---with
\textit{Disco Lighting} included as a composite stress condition. The figure presents the illumination taxonomy (left), representative simulated perturbations (center), and physically interpretable control parameters defining three ordered severity levels from mild to severe for Dark, Cold, Spot, and Strobe (right). We evaluate policies under nine
simulated perturbations and complement simulation with controlled physical
experiments on a real ARX platform, including a localized physical implementation of Strobe (\textit{bottom}).}
\label{fig:main}
\end{figure*}

%%%%%%%%%%%%%%%%%%%%%%%%%%%%%%%%%%%%%%%%%%%%%%%%%%%%%%%%%%%%%%%%%%%%%%%%%%%%%%%%
% 问题背景 --> 现有工作的不足 --> 问题定义和method --> 具体实现和实验规模
\section{INTRODUCTION}

Vision-based robotic manipulation policies have made substantial progress in increasingly diverse tasks and environments~\cite{chi2025diffusion,kim2024openvla,black2024pi_0,bjorck2025gr00t,zhao2023learning,brohan2022rt,brohan2023rt}. However, real-world deployment inevitably exposes robots to illumination conditions that differ from those encountered during training. Such variation extends well beyond changes in global brightness. A mobile manipulator may move from a bright to a dim zone (intensity), operate under light sources of different color temperature (chromaticity), work beside a task lamp that creates a localised highlight (spatial non-uniformity), observe the scene under flickering artificial lighting (temporal variation), or be overtaken by the shadow of a passing occluder (dynamic shadows). These illumination shifts can affect object appearance, local contrast, and color cues through different mechanisms, potentially leading to perceptual errors, incorrect actions, and ultimately task failure~\cite{hendrycks2019benchmarking}.

Prior work has established illumination variation as an important source of visual distribution shift for robotic manipulation policies~\cite{pumacay2024colosseum,fei2026libero,xie2024decomposing}. However, these benchmarks primarily target broad environmental robustness, with lighting evaluated alongside factors such as object appearance, background, camera viewpoint, and distractors~\cite{zhang2026world}. Two limitations remain. First, illumination is often instantiated through coarse or coupled lighting settings, making it difficult to attribute a measured performance drop to a specific illumination mechanism. Second, even when graded difficulty is considered, existing evaluations provide a limited characterization of how performance evolves as a single, physically interpretable illumination mechanism is progressively strengthened.
%%%%%%%%

To address these limitations, we introduce LumiBench (Fig.~\ref{fig:main}), an illumination-centric diagnostic benchmark for robotic manipulation policies. LumiBench organizes 
illumination variations according to five dominant mechanisms---global
intensity, chromaticity, spatial non-uniformity, temporal variation, and
dynamic shadows---and implements
them as controlled interventions that
preserve task semantics, scene geometry, robot configuration, camera setup,
and evaluation initialization. For representative mechanisms with
interpretable control variables, LumiBench further evaluates policies over
progressively increasing perturbation severity. This formulation moves beyond
asking whether lighting affects robotic manipulation and instead investigates
three questions: (1) how illumination robustness varies across perturbation
mechanisms, policies, and tasks; (2) how policy performance evolves as
perturbation severity increases; and (3) whether selected illumination
vulnerabilities identified in simulation persist under qualitatively
corresponding physical lighting conditions.

We instantiate LumiBench in RoboTwin 2.0 and evaluate five policies across ten manipulation tasks under one nominal condition and nine illumination perturbations, complemented by controlled physical experiments on a representative subset. Our results reveal strongly mechanism-dependent robustness patterns: FastWAM is far more vulnerable to Grating than to Strobe, whereas LingBot-VA exhibits the reverse ordering. Nominal competence alone does not reliably indicate illumination robustness: averaged across nine illumination perturbations, OpenVLA-OFT retains 88.3\% of its Base success rate, compared with 46.1\% for FastWAM despite FastWAM's higher nominal performance.

Our contributions are threefold:

1. We formulate illumination robustness as a controlled intervention problem
and introduce a mechanism-structured evaluation space covering global
intensity, chromaticity, spatial non-uniformity, temporal variation, and
dynamic shadows, together with a composite illumination stress condition.

2. We introduce a paired severity-response evaluation protocol
that separates sensitivity to perturbation onset from further
degradation under increasing severity.

3. We instantiate LumiBench in RoboTwin 2.0 and evaluate five representative
policy families across ten manipulation tasks, complemented by controlled physical experiments that reproduce selected
simulated vulnerabilities, notably the strong sensitivity to localized Spot
illumination.

\section{Related Work}
\label{sec:related_work}

\subsection{Benchmarks for Robotic Manipulation}

RLBench~\cite{james2020rlbench} and Meta-World~\cite{yu2020meta} established early multi-task and meta-RL suites, and later benchmarks turned to lifelong learning, real-world evaluation, reproducibility, and compositional generalization through LIBERO~\cite{liu2023libero}, TOTO~\cite{zhou2023train}, SceneReplica~\cite{khargonkar2024scenereplica}, and GEMBench~\cite{garcia2025towards}. RoboTwin~\cite{mu2025robotwin} and its successor RoboTwin 2.0~\cite{chen2025robotwin} introduced generative digital-twin data generation with structured domain randomization including lighting, while RoboDojo~\cite{chen2026robodojo} unifies simulation-and-real evaluation. Generalist policies such as Octo~\cite{team2024octo}, VIMA~\cite{jiang2023vimageneralrobotmanipulation}, and DreamTrajectory~\cite{yang2026dreamtrajectory} have scaled alongside large datasets such as Open X-Embodiment~\cite{o2024open}, BridgeData V2~\cite{walke2023bridgedata}, and DROID~\cite{khazatsky2024droid}, which expose policies to illumination diversity only incidentally through uncontrolled collection sites.

These works primarily target task generalization, data scale, or broad environmental diversity, treating illumination as fixed, randomized, or one factor among many.

\subsection{Robustness Evaluation under Distribution Shift}

Recent work questions whether nominal success reflects true robustness. Xie et al.~\cite{xie2024decomposing} analyze the generalization gap of imitation-learning policies across controlled visual factors including lighting, and RoboNVS~\cite{cai2026beyond} studies multi-view demonstration synthesis under camera shifts. THE COLOSSEUM~\cite{pumacay2024colosseum} evaluates 20 tasks across 14 perturbation axes and finds lighting among the most damaging, with degradation correlating between simulation and physical evaluation. LIBERO-Plus~\cite{fei2026libero} extends LIBERO~\cite{liu2023libero} with seven perturbation factors and five difficulty levels, though its lighting factor only varies intensity, direction, and color, with difficulty defined by aggregate performance rather than controlled severity. RoboTwin 2.0-Plus~\cite{zhang2026world} similarly evaluates VLA and world-action models across seven perturbation dimensions for broad rather than illumination-specific robustness. Image-space corruptions~\cite{hendrycks2019benchmarking} offer a cheaper approximation but fail to capture scene-consistent shading or geometry-coupled dynamics.

\subsection{Illumination Variation and Physical Evaluation}

Domain randomization~\cite{tobin2017domain} showed that randomizing visual factors in simulation aids sim-to-real transfer, and RoboTwin 2.0~\cite{chen2025robotwin} incorporates such randomization over clutter, textures, and lighting. At the image level, training with diverse corruption augmentations~\cite{rusak2020simple,hendrycks2019benchmarking} improves perturbation robustness, motivating our policy-level evaluation. VISER~\cite{zhu2026toward} studies the sim-to-real gap through visual realism, highlighting lighting and material properties for geometric reasoning, \ldots while TOTO~\cite{zhou2023train}, THE COLOSSEUM~\cite{pumacay2024colosseum},
and RoboDojo~\cite{chen2026robodojo} provide physical evaluation under
environmental variation, and SIMPLER~\cite{li2024evaluating} shows that
visually aligned simulation can track real-world policy sensitivity to
distribution shifts. Across these works, lighting mainly serves as training diversity or one component of sim-to-real evaluation rather than the primary object of study.

% 先定义“我们研究什么”，再说明“怎么构造”，最后说明“怎么测”
% ============================================================================
\section{Methodology}
\label{sec:method}

\subsection{Overview}
\label{sec:overview}

We study the robustness of robotic manipulation policies under illumination shifts. Rather than treating illumination as a collection of unrelated visual corruptions, we formulate illumination robustness evaluation as a controlled intervention problem: given the same task semantics, scene configuration, robot state, camera setup, and policy checkpoint, how does task performance change when only the illumination condition is modified?

To this end, we introduce \textbf{LumiBench}, which organizes illumination
variation into five primary mechanisms:
\textbf{intensity}, \textbf{chromaticity}, \textbf{spatial non-uniformity},
\textbf{temporal variation}, and \textbf{dynamic shadows}. We additionally
include \textbf{Disco Lighting} as a composite stress condition combining
chromatic, spatial, and temporal variation.

LumiBench consists of three complementary evaluation components:
\begin{enumerate}
    \item \textbf{Broad illumination evaluation}, which evaluates policies
    under one nominal condition and nine illumination perturbations spanning
    the five primary mechanisms, with Disco Lighting included as a composite
    stress condition;
    \item \textbf{Severity-controlled evaluation}, which evaluates one
    representative perturbation from four primary mechanisms over three
    ordered severity levels; and
    \item \textbf{Controlled physical evaluation}, which tests whether
    selected illumination-sensitivity patterns identified in simulation
    persist under qualitatively corresponding physical lighting conditions.
\end{enumerate}

Throughout the simulation benchmark, task semantics, scene geometry, object initialization, robot state, camera configuration, policy checkpoint, and task-initialization seed are held fixed across illumination conditions. In the physical evaluation, the task protocol and camera poses are fixed, while exact object placement may vary slightly due to manual resetting.

% ============================================================================
\subsection{Broad Illumination Evaluation}
\label{sec:broad_evaluation}

Real-world illumination can vary in intensity, chromaticity, spatial
distribution, temporal behavior, and shadow structure. LumiBench therefore
organizes illumination perturbations according to these five primary
mechanisms and instantiates representative scene-level lighting interventions
for each.

All perturbations are implemented by modifying scene-level lighting rather than post-processing camera observations. We instantiate LumiBench in RoboTwin 2.0 using a modular SAPIEN-based~\cite{xiang2020sapien} illumination backend that controls ambient illumination, directional and spot lights, light color, source geometry, shadow casting, and temporal modulation.

The broad evaluation contains ten conditions: \textbf{Base}, \textbf{Dark},
\textbf{Warm}, \textbf{Cold}, \textbf{Random}, \textbf{Spot},
\textbf{Grating}, \textbf{Disco Lighting}, \textbf{Strobe}, and
\textbf{Moving Shadow}. \textbf{Base} serves as the nominal reference,
while the remaining nine conditions introduce controlled illumination shifts.
The representative illumination conditions and control parameters are
summarized in Fig.~\ref{fig:main}.

For a policy $\pi$, task $T$, and task initialization $s_0$, we construct paired evaluation environments
\begin{equation}
\mathcal{E}_{\mathrm{Base}}(T,s_0)
\quad \text{and} \quad
\mathcal{E}_{l}(T,s_0),
\label{eq:paired_env}
\end{equation}
which differ only in illumination condition $l$. Base and perturbed rollouts use identical task-initialization seeds. For stochastic illumination conditions, lighting randomness is controlled by a separate fixed seed schedule so that task pairing is preserved across conditions.

\paragraph{Broad robustness metrics.}
For policy $p$, task $t$, and illumination condition $l$, task success rate is
defined as
\begin{equation}
SR_{p,t,l}
=
\frac{1}{N}
\sum_{i=1}^{N}
\mathbf{1}
\left[\mathrm{success}_i\right].
\label{eq:success_rate}
\end{equation}

Because perturbed success rate alone may conflate illumination robustness with
nominal task competence, we additionally report the illumination-induced
performance change
\begin{equation}
\Delta SR_{p,t,l}
=
SR_{p,t,l}
-
SR_{p,t,\mathrm{Base}}.
\label{eq:sr_change}
\end{equation}
Negative values indicate degradation relative to nominal illumination.

We additionally report policy-level normalized robustness. Let
\begin{equation}
\bar{SR}_{p,l}
=
\frac{
1
}{
|\mathcal{T}|
}
\sum_{t\in\mathcal{T}} SR_{p,t,l}
\label{eq:task_averaged_sr}
\end{equation}
denote the task-averaged success rate of policy $p$ under condition $l$. We define
\begin{equation}
R_{p,l}
=
\frac{
\bar{SR}_{p,l}
}{
\bar{SR}_{p,\mathrm{Base}}
}.
\label{eq:normalized_robustness}
\end{equation}
$R_{p,l}$ measures the fraction of nominal task-averaged performance retained
under an illumination shift.

We further summarize policy-level mean retention across the nine
illumination perturbations as
\begin{equation}
R_p
=
\frac{1}{|\mathcal{L}_{\mathrm{pert}}|}
\sum_{l\in\mathcal{L}_{\mathrm{pert}}}
R_{p,l},
\label{eq:mean_retention}
\end{equation}
where $\mathcal{L}_{\mathrm{pert}}$ denotes the set of non-Base illumination
conditions. 

Policy--task pairs with near-zero Base success are interpreted cautiously,
since a small $\Delta SR$ in this regime may reflect a floor effect rather
than genuine illumination robustness.

% ============================================================================
\subsection{Severity-Controlled Evaluation}
\label{sec:severity}

Evaluation under a single perturbed condition does not reveal how policy
robustness evolves as the illumination shift becomes stronger. We therefore
extend the paired evaluation protocol with three ordered severity levels,
denoted as $L_1$, $L_2$, and $L_3$, corresponding to mild, moderate, and
severe perturbations.

Rather than defining severity for every lighting condition, we restrict
severity sweeps to four representative perturbations with clear and physically
interpretable ordered controls:
\begin{equation}
\mathcal{L}_{\mathrm{sev}}
=
\{
\text{Dark},
\text{Cold},
\text{Spot},
\text{Strobe}
\}.
\label{eq:severity_conditions}
\end{equation}

Dark, Cold, and Spot use predominantly one-dimensional controls for intensity,
chromaticity, and spatial non-uniformity, respectively. Strobe uses an ordered
temporal schedule that jointly varies switching frequency and dark-phase
exposure. Other conditions involve less interpretable coupling or stochastic
variation and are therefore evaluated only at canonical settings.

\paragraph{Dark.}
For Dark, severity is controlled by progressively reducing global
illumination while keeping the illumination geometry and color fixed.
For $L_1$, $L_2$, and $L_3$, the
(ambient, key, fill, back) intensities are set to
$(0.025,\,0.20,\,0.090,\,0.040)$,
$(0.010,\,0.10,\,0.045,\,0.020)$, and
$(0.003,\,0.045,\,0.018,\,0.008)$, respectively.

\paragraph{Cold.}
For Cold, severity is controlled using three progressively stronger blue/cyan
illumination chromaticities. The RGB ratios for $L_1$, $L_2$, and $L_3$ are
set to $[0.55,\,0.75,\,1.0]$, $[0.28,\,0.58,\,1.0]$, and
$[0.10,\,0.38,\,1.0]$, respectively. Each chromaticity is luminance-matched
using Rec.~709 luminance normalization so that chromaticity remains the
dominant source of variation across severity levels.

\paragraph{Spot.}
For Spot, severity is controlled by increasing the spotlight intensity while
keeping its position, orientation, color, cone angles, and background
illumination fixed. The spotlight intensities for $L_1$, $L_2$, and $L_3$ are
set to 5.0, 8.0, and 11.0 simulator units, respectively. Increasing spotlight
intensity produces progressively stronger local contrast between the
illuminated region and its surroundings.

\paragraph{Strobe.}
Strobe illumination alternates between fixed bright and dark illumination
states using a periodic square-wave pattern. Across severity levels, the bright
and dark intensities, light geometry, color, and shadow configuration are kept
fixed.

Severity is controlled through two temporal parameters: the switching
frequency $f$ and the bright-phase duty cycle $D$. Higher frequency produces
more frequent illumination transitions, while a smaller duty cycle increases
the fraction of time spent in the dark phase. We define
\begin{equation}
\begin{aligned}
(f,D)_{L_1} &= (1\,\mathrm{Hz},\,0.65),\\
(f,D)_{L_2} &= (2\,\mathrm{Hz},\,0.50),\\
(f,D)_{L_3} &= (4\,\mathrm{Hz},\,0.35).
\end{aligned}
\label{eq:strobe_severity}
\end{equation}

Thus, increasing severity jointly increases the temporal switching rate and
dark-phase exposure. We treat $L$ as an ordinal severity variable and do not
attribute the resulting performance change to either temporal factor in
isolation.
% 指标定义了但是没有用，也没有分析到，考虑是否直接删除或者简要在结果中说明
\paragraph{Severity evaluation.}
For each perturbation, we report the success rate at Base ($L_0$) and at the
three ordered severity levels ($L_1$--$L_3$). These measurements characterize
the severity-response pattern directly and distinguish sensitivity to the
initial introduction of a perturbation from any additional degradation as its
severity increases. We do not assume a linear or strictly monotonic
relationship between perturbation strength and policy performance. Severity
levels are ordered within each perturbation and are not assumed to be
quantitatively comparable across different illumination mechanisms.

% ============================================================================
\subsection{Controlled Real-World Evaluation}
\label{sec:real_world}

Large-scale simulation provides reproducible and tightly controlled
evaluation, but robotic policies ultimately operate under physical lighting
conditions. We therefore complement the simulation benchmark with controlled
real-world experiments using selected physical illumination conditions.

The physical evaluation considers \textbf{Base}, \textbf{Warm},
\textbf{Dark}, \textbf{Spot}, and \textbf{Strobe}.
Spot is produced using a fixed localized directional light, whereas the physical Strobe condition is implemented by intermittently switching the same localized light on and off. This implementation differs from the simulated Strobe perturbation, which
modulates global scene illumination. Consequently, the physical Strobe
condition couples spatial localization with temporal switching and does not
constitute a mechanism-matched realization of the simulated global Strobe
perturbation. We therefore treat it as a controlled physical stress condition
rather than as a direct physical counterpart of simulated Strobe.

Camera pose and task configuration are kept fixed across conditions, and
automatic exposure and white balance are disabled to prevent camera-side
adaptation from compensating for the intended illumination changes.

For Dark and Spot, the moderate and severe physical settings are designed as
qualitative counterparts of the simulated $L_2$ and $L_3$ conditions,
respectively. We do not require numerical equivalence between simulator
lighting parameters and physical lamp parameters.

For illumination mechanisms with qualitatively corresponding simulated and
physical conditions, we compare illumination-induced performance changes for
matched policy--task configurations:

\begin{equation}
\begin{aligned}
\Delta SR^{\mathrm{sim}}_{p,t,l}
&= SR^{\mathrm{sim}}_{p,t,l}
 - SR^{\mathrm{sim}}_{p,t,\mathrm{Base}},\\
\Delta SR^{\mathrm{real}}_{p,t,l}
&= SR^{\mathrm{real}}_{p,t,l}
 - SR^{\mathrm{real}}_{p,t,\mathrm{Base}}.
\end{aligned}
\label{eq:real_world_change}
\end{equation}

In the present study, this correspondence analysis is applied to Dark and Spot.
Physical Strobe is reported separately because its spatially localized
implementation does not have a mechanism-matched simulated counterpart.

\section{Experiments}
\label{sec:experiments}

We organize our experiments around three questions: (1) how illumination
robustness varies across perturbation mechanisms, policies, and tasks; (2) how
policy performance changes as illumination severity increases; and (3) whether
selected illumination vulnerabilities identified in simulation persist on a
physical robot.

\subsection{Experimental Setup}
\label{sec:exp_setup}

\paragraph{Simulation.}
We evaluate five policies on ten RoboTwin 2.0 tasks
(five single-arm and five bimanual).
Each policy is jointly fine-tuned across the ten tasks using 50 demonstrations
per task collected under Base illumination with lighting randomization disabled,
yielding one multi-task checkpoint per policy. No policy is adapted to the test
illumination conditions. We evaluate each policy--task pair under Base and nine
illumination perturbations, using 100 episodes per configuration.

\paragraph{Real-world setup.}
We evaluate $\pi_{0.5}$ and FastWAM on Adjust Bottle,
Beat Block Hammer, and Stack Cube using an ARX X5
robotic platform equipped with three cameras. Stack Cube is a physical-only task without a simulated counterpart and is
therefore excluded from the simulation--real correspondence analysis. Camera poses and
the task reset protocol remain fixed across conditions. We evaluate
Base, Warm, Dark, Spot, and Strobe illumination, with moderate and severe
settings for Dark, Spot, and Strobe. Strobe is produced by intermittently
switching the same localized directional light used for Spot.
Automatic exposure and white balance
are disabled during evaluation. We conduct 16 trials per policy–task–condition configuration. FastWAM uses a three-task mixed checkpoint covering all three physical evaluation tasks, whereas $\pi_{0.5}$ uses a separate task-specific checkpoint for each task. This choice follows our preliminary empirical observations that FastWAM achieves substantially better performance when jointly fine-tuned on multiple tasks than when trained separately on individual tasks.

\paragraph{Metrics.}
We report success rate (SR), signed success-rate change relative to Base
($\Delta SR$, in percentage points), and policy-level mean retention ($R_p$).

\subsection{Robustness under Diverse Illumination}
\label{sec:main_results}
\begin{figure}[t]
\centering
\includegraphics[width=\columnwidth]{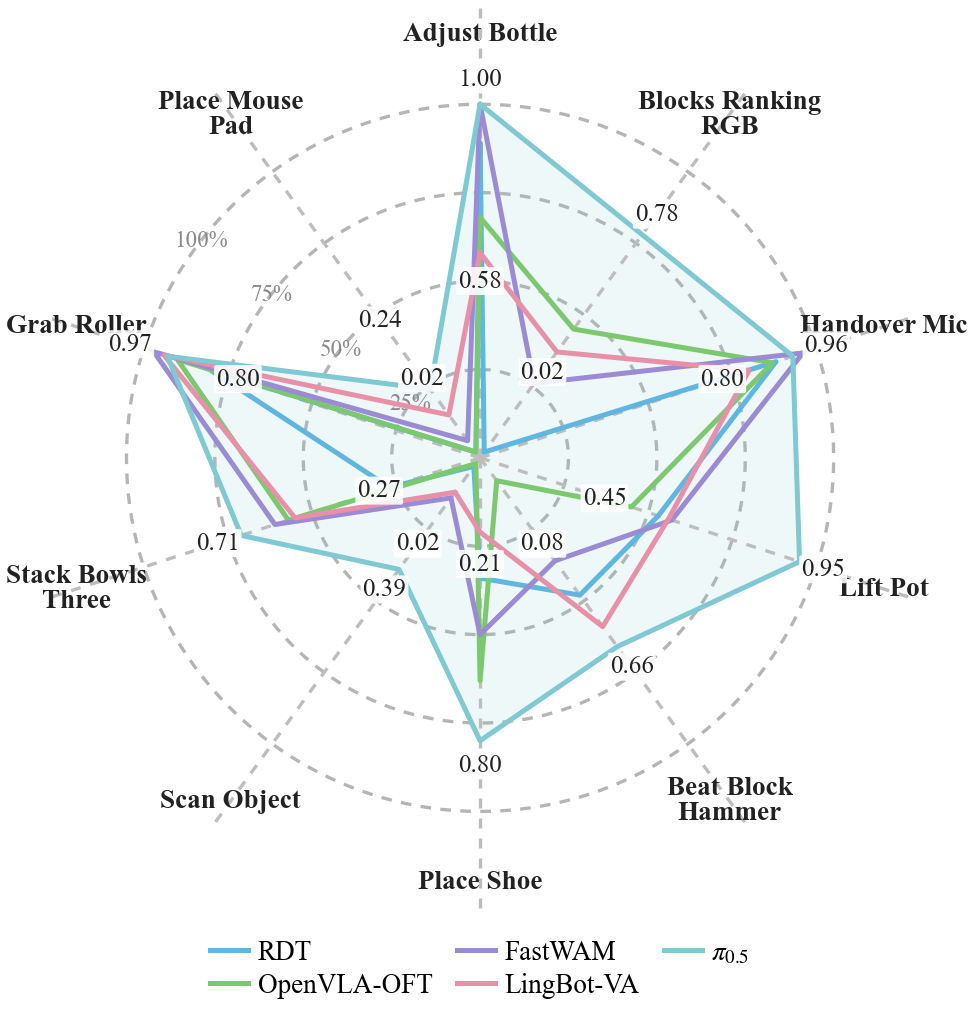}
\caption{Base success rates of the five policies across ten RoboTwin tasks.
For each task, the outer and inner numbers denote the highest and lowest
success rates among the five policies.}
\label{fig:task_radar}
\end{figure}

\begin{figure}[t]
\centering
\includegraphics[width=\columnwidth]{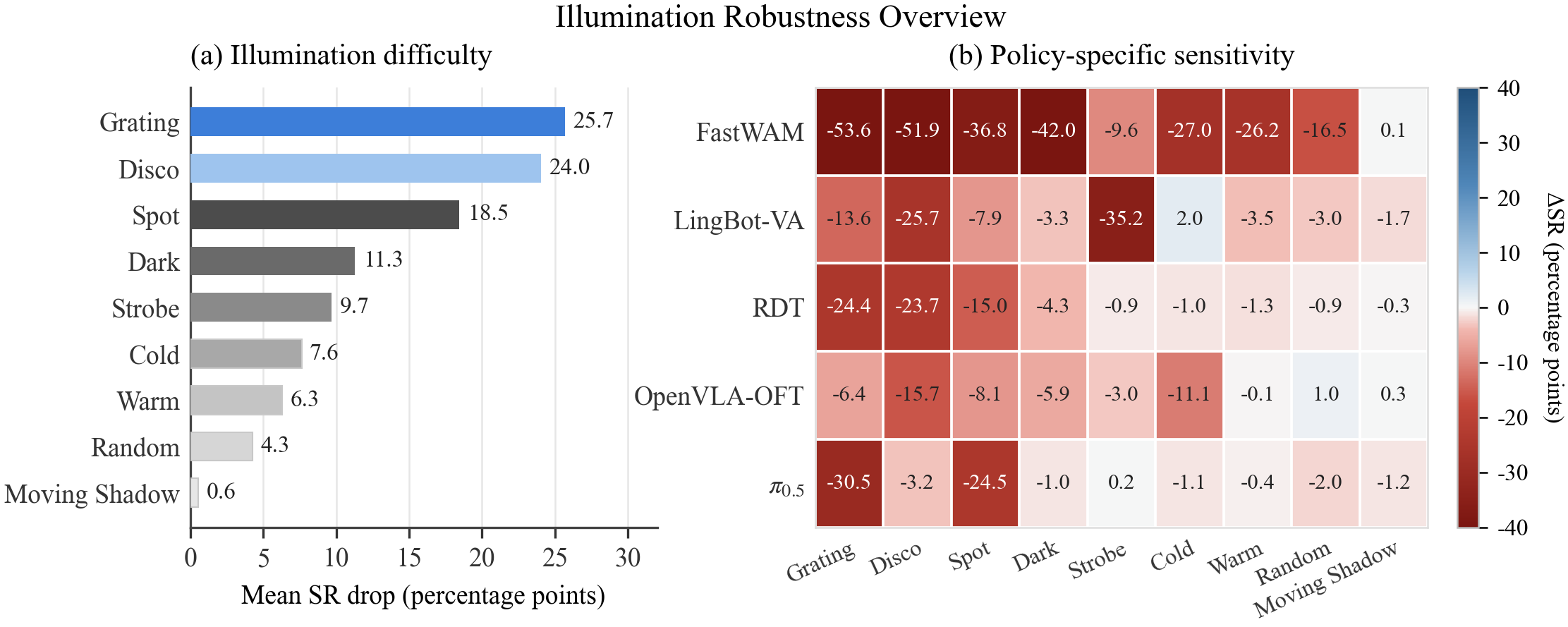}
\caption{\textbf{Illumination robustness overview.}
(a) Mean success-rate drop by perturbation under the canonical benchmark
settings, averaged across policies. (b) Per-policy, per-condition $\Delta SR$
relative to Base. Spatial and composite perturbations (Grating, Disco, Spot)
are most damaging on average, while sensitivity rankings vary substantially
across policies (e.g., FastWAM vs.\ LingBot-VA).}
\label{fig:robustness_overview}
\end{figure}

% 每个task平均or每个policy平均，注意claim实验器材也可能影响任务成功率
Table~\ref{tab:main_benchmark} reports success rates averaged over the ten
tasks, and Fig.~\ref{fig:robustness_overview} summarizes the corresponding
illumination-induced changes under the canonical benchmark settings:
perturbations ranked by mean drop in (a) and per-policy $\Delta SR$ in (b).
Task-level Base rates are shown in Fig.~\ref{fig:task_radar}.

\begin{table*}[t]
\centering
\caption{Average success rate (\%) across ten RoboTwin tasks.
Mean retention $R_p$ denotes the average fraction of Base performance
retained across the nine illumination perturbations. Higher is better.}
\label{tab:main_benchmark}
\scriptsize
\resizebox{\textwidth}{!}{
\begin{tabular}{lccccccccccc}
\toprule
Policy & Base & Dark & Warm & Cold & Random & Spot & Grating & Disco &
Strobe & Moving Shadow & Mean Ret. (\%) \\
\midrule
RDT~\cite{liu2025rdt}
& 42.6 & 38.3 & 41.3 & 41.6 & 41.7 & 27.6 & 18.2 & 18.9 & 41.7 & 42.3 & 81.3 \\
OpenVLA-OFT~\cite{kim2025fine}
& 46.7 & 40.8 & 46.6 & 35.6 & 47.7 & 38.6 & 40.3 & 31.0 & 43.7 & 47.0 & 88.3 \\
FastWAM~\cite{yuan2026fast}
& 54.3 & 12.3 & 28.1 & 27.3 & 37.8 & 17.5 & 0.7 & 2.4 & 44.7 & 54.4 & 46.1 \\
$\pi_{0.5}$~\cite{intelligence2025pi_}
& 73.9 & 72.9 & 73.5 & 72.8 & 71.9 & 49.4 & 43.4 & 70.7 & 74.1 & 72.7 & 90.4 \\
LingBot-VA~\cite{li2026causal}
& 48.7 & 45.4 & 45.2 & 50.7 & 45.7 & 40.8 & 35.1 & 23.0 & 13.5 & 47.0 & 79.0 \\
\bottomrule
\end{tabular}}
\end{table*}

Under these canonical settings, Grating, Disco, and Spot produce by far the
largest average drops, whereas uniform changes in intensity or colour are less
damaging on average and Moving Shadow is essentially harmless. The heatmap, however, shows that each
policy has a distinct vulnerability profile rather than a scaled version of
this ranking. $\pi_{0.5}$ is nearly invariant to everything except spatial
non-uniformity; LingBot-VA tolerates all static conditions but collapses under
the two with a temporal component (Strobe and Disco); RDT is affected mainly
by spatial and composite conditions; OpenVLA-OFT shows broad but mild
sensitivity; and FastWAM degrades under almost every mechanism. These profiles
are not nested, so a ranking obtained under one mechanism does not predict the
ranking under another, and no single perturbation can stand in for
illumination robustness in general.

Nominal competence does not reliably indicate illumination robustness.
$\pi_{0.5}$ has both the highest Base SR and the highest mean retention
(90.4\%), but FastWAM, second in Base SR, retains only 46.1\%, whereas
OpenVLA-OFT starts lower and retains 88.3\%. The two largest single-condition
drops in the benchmark occur for FastWAM and LingBot-VA. However, the present
evaluation does not isolate the effects of policy architecture, pretraining
data, or fine-tuning procedure, and these differences should therefore not be
attributed to any single design choice.

Finally, sensitivity depends on the task as well. Cold illumination sharply
degrades Blocks Ranking RGB for OpenVLA-OFT and FastWAM while leaving
$\pi_{0.5}$ largely unaffected, consistent with differing reliance on colour
cues. For $\pi_{0.5}$ itself, Grating is catastrophic on Adjust Bottle yet
benign on Handover Mic. Illumination robustness is thus a joint property of
policy, task, and perturbation mechanism, not a scalar attribute of a policy.

\begin{figure}[t]
    \centering
    \includegraphics[width=\columnwidth]{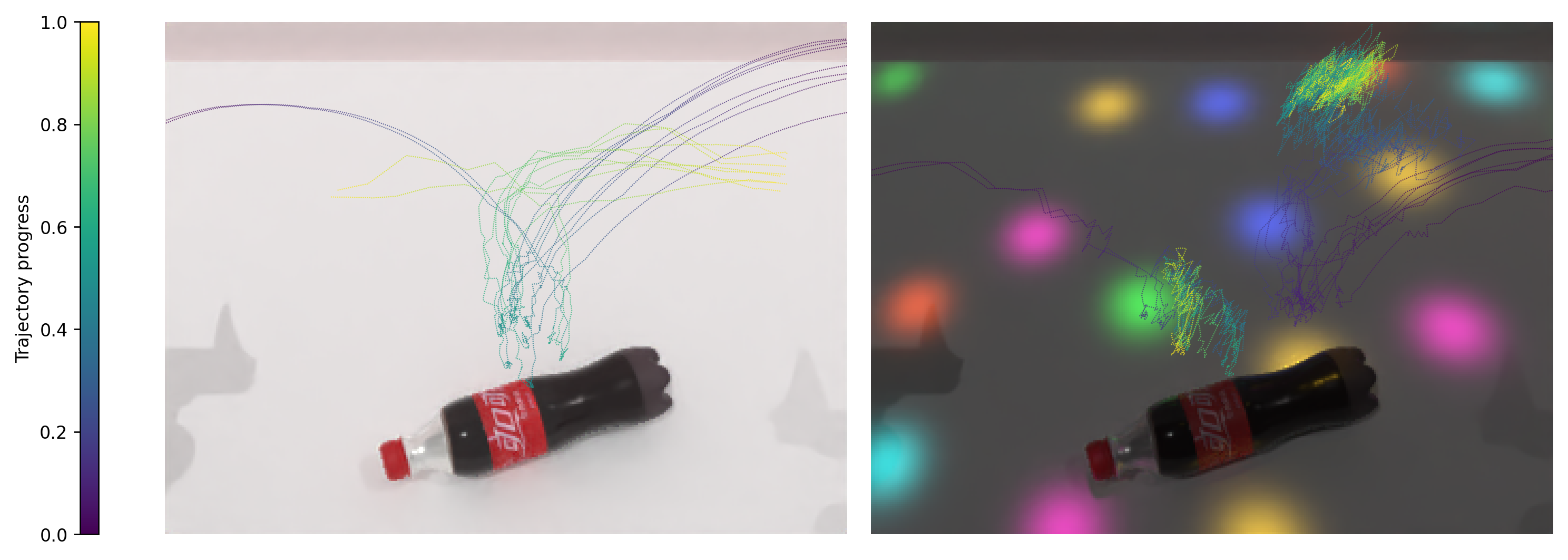}
    \caption{End-effector trajectories on the Adjust Bottle task
    under Base (left) and Disco Lighting (right).
    Colors indicate normalized progress along each projected path.}
    \label{fig:illumination_example}
\end{figure}

Fig.~\ref{fig:illumination_example} provides a qualitative
example on the Adjust Bottle task. Under matched initial
conditions, Base and Disco Lighting produce markedly different
end-effector trajectories, illustrating how illumination
changes can alter manipulation behavior.

\subsection{Robustness across Severity Levels}
\label{sec:severity_results}

We next evaluate Dark, Cold, Spot, and Strobe at three ordered severity
levels. Dark progressively reduces global illumination, Cold strengthens the
blue/cyan chromatic shift, and Spot increases localized illumination contrast.
For Strobe, severity is an ordered perturbation schedule that jointly
increases switching frequency and dark-phase exposure; we therefore do not
attribute its effect to either temporal factor in isolation.

\begin{table}[t]
\centering
\caption{Mean success rate (\%) across five policies and ten tasks under
Base illumination ($L_0$) and increasing perturbation severity.
$L_2$ corresponds to the canonical condition in
Table~\ref{tab:main_benchmark}.}
\label{tab:severity_summary}
\small
\begin{tabular}{lcccc}
\toprule
Perturbation & $L_0$ (Base) & $L_1$ & $L_2$ & $L_3$ \\
\midrule
Dark   & 53.2 & 46.6 & 41.9 & 38.3 \\
Cold   & 53.2 & 49.5 & 45.6 & 44.4 \\
Spot   & 53.2 & 35.6 & 34.8 & 34.2 \\
Strobe & 53.2 & 44.1 & 43.5 & 41.1 \\
\bottomrule
\end{tabular}
\end{table}

\begin{figure*}[t]
\centering
\includegraphics[width=\textwidth]{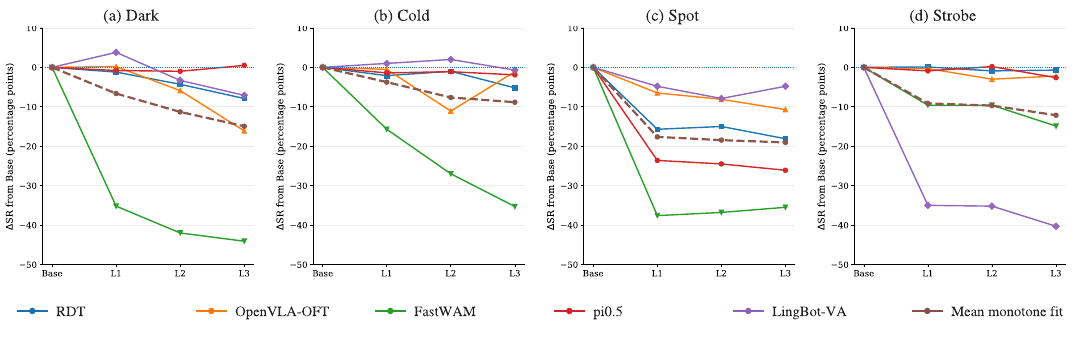}
\caption{Success-rate changes relative to Base (in percentage points), averaged across ten tasks, under increasing illumination severity for Dark, Cold, Spot, and Strobe.}
\label{fig:severity_curves}
\end{figure*}

% 郭恩明：did you do any finetuning on randomized lighting conditions? Did you find any finetuning methods to be more effective?
Fig.~\ref{fig:severity_curves} reveals three qualitatively distinct
severity-response regimes. First, \textbf{progressive degradation} appears
under Dark and Cold, where performance generally decreases as severity
increases, with FastWAM showing the strongest decline. Second,
\textbf{onset-dominated degradation} appears under Spot: most policies incur
a substantial loss from Base to $L_1$, followed by comparatively limited
additional degradation from $L_1$ to $L_3$. Third, Strobe exhibits strongly
\textbf{policy-specific temporal sensitivity}; LingBot-VA degrades sharply at
$L_1$ and deteriorates further toward $L_3$, whereas the other policies show
substantially smaller changes.

These curves distinguish sensitivity to perturbation onset from stability
under severity escalation. For example, $\pi_{0.5}$ changes relatively little
from $L_1$ to $L_3$ under Spot despite retaining a large performance gap from
Base. Local reversals between adjacent severity levels occur for several
policies. Given the finite number of closed-loop rollouts, we do not interpret
these small reversals as evidence that stronger perturbations systematically
improve performance; they may instead reflect sampling variability or
nonlinear interactions between illumination and scene appearance. Overall,
severity-response profiles are both policy- and mechanism-dependent and
cannot be summarized by a single monotonic degradation model.

\subsection{Real-World Evaluation}
\label{sec:real_results}

We finally examine whether illumination-induced failures observed in
simulation also arise on a physical robot. Table~\ref{tab:real_results}
reports real-world results for $\pi_{0.5}$ and FastWAM on three
representative tasks. Each policy--task--condition configuration is evaluated
over 16 trials.

\begin{table*}[t]
\centering
\caption{Real-world successful trials out of 16 under controlled physical
illumination. M and S denote moderate and severe settings, respectively.
The Strobe condition is implemented by intermittently switching the same
localized directional light used for Spot.}
\label{tab:real_results}
\scriptsize
\resizebox{\textwidth}{!}{
\begin{tabular}{llcccccccc}
\toprule
Policy & Task & Base & Warm & Dark-M & Dark-S &
Spot-M & Spot-S & Strobe-M & Strobe-S \\
\midrule
\multirow{3}{*}{$\pi_{0.5}$}
& Adjust Bottle
& 16/16 & 14/16 & 14/16 & 13/16 & 1/16 & 0/16 & 4/16 & 0/16 \\
& Beat Block Hammer
& 14/16 & 15/16 & 1/16 & 0/16 & 0/16 & 0/16 & 1/16 & 0/16 \\
& Stack Cube
& 10/16 & 12/16 & 8/16 & 0/16 & 0/16 & 0/16 & 0/16 & 0/16 \\
\midrule
\multirow{3}{*}{FastWAM}
& Adjust Bottle
& 16/16 & 14/16 & 0/16 & 0/16 & 0/16 & 0/16 & 0/16 & 0/16 \\
& Beat Block Hammer
& 16/16 & 16/16 & 6/16 & 7/16 & 0/16 & 0/16 & 0/16 & 0/16 \\
& Stack Cube
& 0/16 & 0/16 & 0/16 & 0/16 & 0/16 & 0/16 & 0/16 & 0/16 \\
\bottomrule
\end{tabular}}
\end{table*}

The trials reveal substantial illumination sensitivity on the
physical platform. Under Base illumination, $\pi_{0.5}$ achieves success rates
of 62.5--100.0\% across the three tasks, and Warm illumination causes only
moderate changes. In contrast, localized illumination, whether steady (Spot) or intermittent
(Strobe), produces severe degradation. Spot reduces $\pi_{0.5}$ to at most 6.25\% under
the moderate setting and to 0\% under the severe setting, while Strobe yields
similarly low success rates. Dark exhibits stronger task dependence:
$\pi_{0.5}$ remains relatively stable on Adjust Bottle under Dark-M, but
degrades sharply on Beat Block Hammer and Stack Cube.

FastWAM shows an even sharper failure on Adjust Bottle: it succeeds in all
Base trials and retains 87.5\% SR under Warm illumination, but fails all trials
under Dark, Spot, and Strobe. Its uniformly zero SR on Stack Cube
should not be interpreted as illumination-induced degradation because the
three-task mixed checkpoint already achieves 0\% task success under Base.
Qualitative inspection shows that the policy occasionally grasps a block but
either fails to acquire it reliably or cannot complete the required stacking
sequence. This result therefore reflects insufficient nominal task competence
for the full success criterion, preventing a meaningful robustness comparison
on this policy--task pair.

\begin{table}[t]
\centering
\caption{Simulation--real comparison of illumination-induced
success-rate changes ($\Delta SR$, percentage points).}
\label{tab:sim_real_delta}
\scriptsize
\setlength{\tabcolsep}{2.2pt}
\begin{tabular}{@{}llrrrrr@{}}
\toprule
& & \multicolumn{2}{c}{Dark} &
\multicolumn{2}{c}{Spot} & Strobe$^{*}$ \\
Policy & Task & Sim & Real & Sim & Real & Real \\
\midrule
\multirow{2}{*}{$\pi_{0.5}$}
& Adjust Bottle & -2.0 & -12.5 & -62.0 & -93.8 & -75.0 \\
& Beat Block    & -11.0 & -81.3 & -15.0 & -87.5 & -81.3 \\
\midrule
\multirow{2}{*}{FastWAM}
& Adjust Bottle & -70.0 & -100.0 & -73.0 & -100.0 & -100.0 \\
& Beat Block    & -34.0 & -62.5 & -36.0 & -100.0 & -100.0 \\
\bottomrule
\end{tabular}

\smallskip
\begin{minipage}{0.78\columnwidth}
\scriptsize
\raggedright
Sim: $L_2$ for Dark and Spot; Real: moderate settings.\\
$^{*}$Localized Strobe has no mechanism-matched
simulated counterpart.\\
Stack Cube is a physical-only task with no simulated
counterpart and is therefore omitted.
\end{minipage}
\end{table}

Table~\ref{tab:sim_real_delta} shows that Spot exhibits the clearest
simulation--real correspondence among the evaluated perturbations. Spot reduces performance in all four valid policy--task pairs in both domains,
with the chosen physical settings generally producing larger drops. Dark also
causes substantial degradation in the physical experiments, although its
magnitude is more task-dependent and differs from the simulated results.

The physical Strobe condition is implemented by intermittently switching the
same localized light used for Spot. Its performance is comparable to steady
Spot across the evaluated configurations. At the present sample size, and
given the near-floor performance under Spot for several configurations, we
observe no measurable additional degradation attributable to temporal
switching. The physical study therefore does not isolate the temporal
illumination mechanism, and the simulated global Strobe has no
mechanism-matched physical counterpart in this evaluation.

Overall, the physical experiments provide representative evidence that
selected illumination vulnerabilities identified in simulation can persist
under real lighting changes. Because the physical study contains only 16 trials
per configuration, small differences between nearby success rates should not
be over-interpreted. We therefore regard the physical study as representative
validation rather than a comprehensive simulation-to-real evaluation.

\section{Conclusion and Limitations}
\label{sec:conclusion}

We introduced LumiBench, an illumination-centric diagnostic benchmark that organizes scene-level lighting shifts by their dominant physical mechanisms. Paired nominal--perturbed evaluation isolates illumination-induced changes, while severity sweeps characterize how policy performance evolves as representative perturbations strengthen.

Across five policies and ten manipulation tasks, illumination robustness depends strongly on the interaction among policy, task, and perturbation mechanism. Spatially structured and composite conditions produce the largest aggregate degradation, while severity sweeps reveal distinct response regimes, including progressive, onset-dominated, and policy-specific degradation. These findings demonstrate that neither nominal performance nor evaluation under a single illumination shift is sufficient to characterize illumination robustness.

Controlled physical experiments further reproduce pronounced Spot sensitivity and task-dependent degradation under Dark conditions, providing representative evidence that illumination vulnerabilities observed in simulation can persist on real systems. Because the physical Strobe implementation couples localized spatial illumination with temporal switching, it does not isolate an additional temporal effect beyond Spot. Future work will extend LumiBench through mechanism-isolated physical validation, additional simulators and robotic platforms, and evaluation of interactions between illumination and other visual shifts.

\bibliographystyle{IEEEtran}
\bibliography{references}

\end{document}